\documentclass{article}
\usepackage{iclr2027_conference,times}
\iclrfinalcopy

\newcommand{\venuebibliography}{%
  {\small
   \bibliographystyle{iclr2027_conference}%
   \bibliography{references}}%
}

\newcommand{\venuebackmatter}{}

\usepackage[utf8]{inputenc} 
\usepackage[T1]{fontenc}    
\usepackage[hidelinks]{hyperref} 
\usepackage{url}            
\usepackage{booktabs}       
\usepackage{pifont}         
\usepackage{wrapfig}        
\usepackage{amsfonts}       
\usepackage{nicefrac}       
\usepackage{microtype}      
\usepackage{xcolor}         

\usepackage{graphicx}
\usepackage{subcaption}
\usepackage{amsmath}
\usepackage{amssymb}
\usepackage{xspace}
\usepackage{tabularx}
\usepackage{multirow}
\usepackage{makecell}
\usepackage{enumitem}
\usepackage[ruled,vlined]{algorithm2e}

\newcommand{\sysname}{LociNav\xspace}

\newcommand{\lead}[1]{\noindent\textbf{#1}\xspace}

\newcommand{\rev}[1]{#1}

\newcommand{\hide}[1]{}

\title{LociNav: Pose-Indexed Visual Caching and Retrieval for Iterative Object-Goal Navigation}

\author{%
  \textbf{Shuyao Shi}\textsuperscript{1}\qquad
  \textbf{Kang G. Shin}\textsuperscript{1}\thanks{Corresponding author.}\\[2pt]
  \textsuperscript{1}Department of Computer Science, University of Michigan, Ann Arbor, MI, USA\\
  \texttt{\{syshi, kgshin\}@umich.edu}%
}

\begin{document}

\maketitle
\vspace*{-0.1in}

\begin{abstract}
Vision-language model (VLM) driven navigation agents process streaming egocentric video to find objects in unseen environments, yet they discard the visual features computed at each step, thus losing access to useful observations as the context budget fills. When the agent pursues consecutive goals in the same scene, this per-step forgetting wastes both the information and the computation that earlier exploration has produced. We propose LociNav, which maintains a pose-indexed store of computed visual features that grows as the agent explores. The store is organized by spatial landmarks and viewing direction, keeping it compact without discarding distinct viewpoints. When a new object goal is issued, a scoring model selects the most relevant stored observations and assembles a compact, goal-tailored memory block that is prepended to the model's input. Since the stored features need not be re-encoded and the memory block is arranged to maximize key-value (KV) prefix reuse across navigation steps, the agent consults its memory at reduced computational cost. We further construct an iterative object-goal navigation dataset and benchmark by organizing standard HM3D ObjectNav and HM3D-OVON episodes into tours of consecutive goals and incorporating the natively iterative GOAT-Bench. LociNav achieves state-of-the-art performance across the evaluated benchmarks, with its advantage growing significantly as tours deepen, while achieving over 3 Hz on-device inference.

\ificlrfinal
  \par\nobreak\noindent
  \mbox{\textbf{Project Page:} \small
    \textcolor[HTML]{FF1485}{\url{https://stoneshuyao.github.io/locinav/}}}%
\fi
\end{abstract}


\section{Introduction}
\label{sec:intro}

Embodied navigation agents driven by vision-language models (VLMs) have become increasingly capable, learning to find objects, follow instructions, and explore previously unseen environments from streaming egocentric video~\citep{zhang2024navid, zhang2024uninavid, wei2026dualvln, wei2025streamvln}. 
Yet, these agents treat each step in isolation, processing the current observation and discarding it before moving on. A viewpoint the agent has already seen is encoded from scratch if it reappears, whether through backtracking or when a new goal leads through previously explored areas. In iterative settings where the agent pursues consecutive goals in one environment~\citep{krantz2023ivln, khanna2024goat}, this forgetting  wastes both the observations and the computation that earlier exploration produced.

\begin{figure*}[t]
  \centering
  \includegraphics[width=0.95\textwidth]{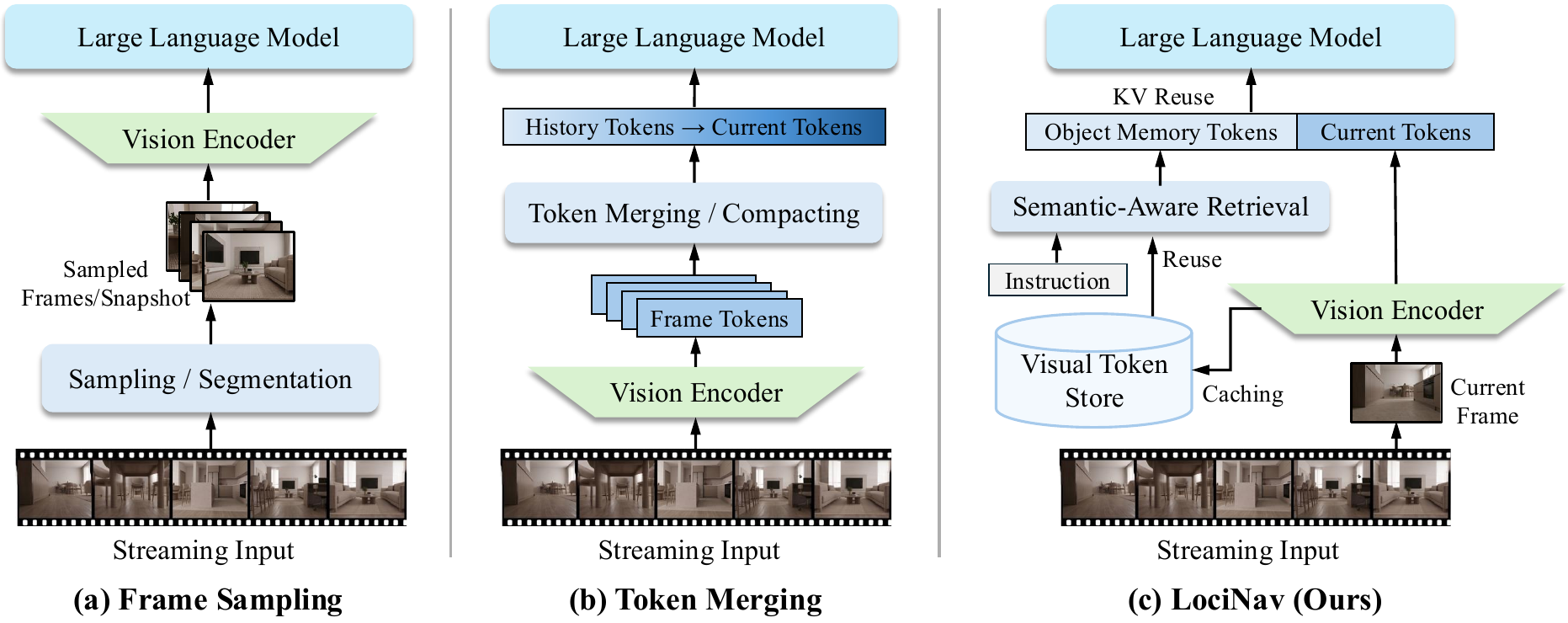}
  \vspace*{-0.1in}
  \caption{\textbf{Comparison of visual memory approaches in VLM-based navigation.} (a)~Frame sampling methods select a subset of raw frames before encoding. (b)~Token merging methods encode all frames and compact the history tokens. (c)~\sysname caches the encoder's output in a persistent store, retrieves goal-relevant observations, and reuses KV states across steps.}
  \label{fig:intro}
  \vspace*{-0.1in}
\end{figure*}

Maintaining useful memory across a long navigation session remains an open challenge. Existing context management strategies such as temporal sampling~\citep{zhang2024navid}, token merging~\citep{zhang2024uninavid}, and sliding-window key-value (KV) caching~\citep{wei2025streamvln} keep the model's input within budget but progressively lose access to earlier observations. Memory-augmented approaches take the opposite direction, building persistent representations of the explored environment. Classical spatial representations such as occupancy maps~\citep{elfes1989using, chaplot2020object} and topological graphs~\citep{chaplot2020neural} are compact and efficient to query but commit to a fixed set of properties at write time, discarding the raw visual detail.
Recent VLM-based methods retain richer information, including synthesized scene snapshots~\citep{yang20253dmem} or text-based environment descriptions~\citep{yang2026efficientnav}, yet they have to reprocess 
this information at each decision step, or supply it to the model without selecting for what is most relevant to the agent's current goal.

Navigation platforms such as robots, drones, and autonomous vehicles typically carry inertial and depth sensors that provide continuous pose estimates, tying each observation to a known position and viewing direction. This spatial grounding opens a possibility that existing methods do not exploit (Fig.~\ref{fig:intro}): the visual features the model computes from each observation can be stored persistently, indexed by where and how they were taken. A later goal in the same environment can then draw on this accumulated record, not by re-encoding past images but by retrieving features that have been computed. The resulting memory grows with exploration and can be queried selectively based on the current goal, supplying relevant past observations to the agent without the cost of reprocessing them.

We propose \sysname, which realizes this idea through a pose-indexed visual feature store and a \rev{goal-directed retrieval mechanism that assembles a compact memory block for the VLM}. The store retains the vision encoder's output as the agent explores, organized by spatial landmarks and viewing direction to consolidate redundant viewpoints. When a new object goal is issued, a scoring model ranks stored observations by relevance to the goal category. \rev{Rather than simply prepending the top-scoring views, which would show the agent where the target was seen but not how to reach it, \sysname assembles the memory block as route guidance:} a candidate frame indicating where the target may be found, path frames previewing the route toward it, and a live frame providing the next step. \rev{A spatial attention bias communicates where each memory frame lies relative to the agent's current pose, acting only on attention from the current observation to the memory block so that the memory tokens' cached KV states remain valid as the agent moves.} Candidate and path frames persist as long as the agent makes progress toward the target, while the live frame updates at each landmark crossing, and the block is ordered by \rev{this update frequency so that the stable prefix maximizes KV cache reuse. Since the store holds already-computed features and the stable prefix avoids redundant prefilling, the agent consults its memory at cost close to memoryless approaches}.

To train and evaluate \sysname on navigation with persistent memory, we construct an iterative object-goal navigation dataset and benchmark by organizing episodes from standard HM3D ObjectNav~\citep{ramakrishnan2021hm3d} and HM3D-OVON~\citep{yokoyama2024ovon} splits into tours where the agent pursues consecutive goals within the same scene without being reset, and incorporate GOAT-Bench~\citep{khanna2024goat} which is natively iterative. Experiments across these benchmarks show that \sysname achieves state-of-the-art success rate across the evaluated benchmarks, with its advantage growing significantly as tours deepen and the memory store accumulates observations. The ViT cache and KV prefix reuse enable \sysname to utilize persistent memory at only around 40 ms additional per-step latency over the memoryless baseline, achieving 3 Hz inference on a workstation GPU and over 0.6 Hz on a resource-limited edge GPU.

\section{Related Work}
\label{sec:related}

\lead{VLM-based Embodied Navigation.} Object-goal navigation requires an agent to locate a target object in an unseen environment~\citep{ramakrishnan2021hm3d}. Recent work leverages large language models for greater flexibility, either as modular planners reasoning over text descriptions of the scene~\citep{long2024instructnav, shah2023lfg, rajvanshi2024saynav} or as end-to-end vision-language-action (VLA) models that process streaming egocentric video and output low-level actions directly~\citep{zhang2024navid, zhang2024uninavid, cheng2024navila, wei2026dualvln, wei2025streamvln}. The latter operate on-device and in real time, avoiding the latency of cloud inference and the dependence on panoramic sensors or pre-built maps. However, the video stream grows continuously and quickly exceeds the model's context capacity. Existing methods address this through online token merging~\citep{zhang2024uninavid}, sliding-window context with spatial pruning~\citep{wei2025streamvln}, or discrete KV cache grouping~\citep{yang2026efficientnav}, all of which compress or discard past observations to fit within a fixed budget. \sysname takes a different approach: it stores the visual features the encoder has already computed, indexed by pose, so that past observations can be recalled without re-encoding.

\lead{Memory for Navigation Agents.} Equipping navigation agents with persistent spatial memory has a long history. Classical approaches maintain occupancy grids~\citep{elfes1989using}, topological maps~\citep{chaplot2020neural}, or scene graphs~\citep{gu2024conceptgraphs}, but commit to a fixed representation at write time and discard the raw visual detail. Recent VLM-based methods retain richer information, such as synthesized scene snapshots~\citep{yang20253dmem} or text-based environment descriptions~\citep{yang2026efficientnav}, yet they reprocess this information at each decision step or cache text rather than visual computation. \sysname stores the vision encoder's output directly, indexed by pose, so that retrieval involves no re-encoding and the cached features can be reused during inference.

\lead{Object-Goal Navigation.} Object-goal navigation spans modular systems with learned semantic maps~\citep{chaplot2020object, yokoyama2024vlfm, busch2025one}, LLM-based planners~\citep{yang2026efficientnav}, and end-to-end policies~\citep{wijmans2019ddppo, ramrakhya2023pirlnav, yadav2023ovrl}. Standard benchmarks such as HM3D ObjectNav~\citep{habitatchallenge2023} and HM3D-OVON~\citep{yokoyama2024ovon} evaluate each episode independently, resetting the agent between goals. IVLN~\citep{krantz2023ivln} introduced iterative evaluation for vision-and-language navigation, MultiON~\citep{wani2020multion} formulated sequential multi-object search without resets, and GOAT-Bench~\citep{khanna2024goat} evaluates multi-goal navigation with mixed modalities. We extend iterative object-goal evaluation to photorealistic HM3D scenes and open-vocabulary categories by organizing standard episodes into tours of consecutive goals, directly testing whether accumulated experience improves later navigation.

\section{Design of \sysname}
\label{sec:method}

\begin{figure*}[t]
  \centering
  \includegraphics[width=\textwidth]{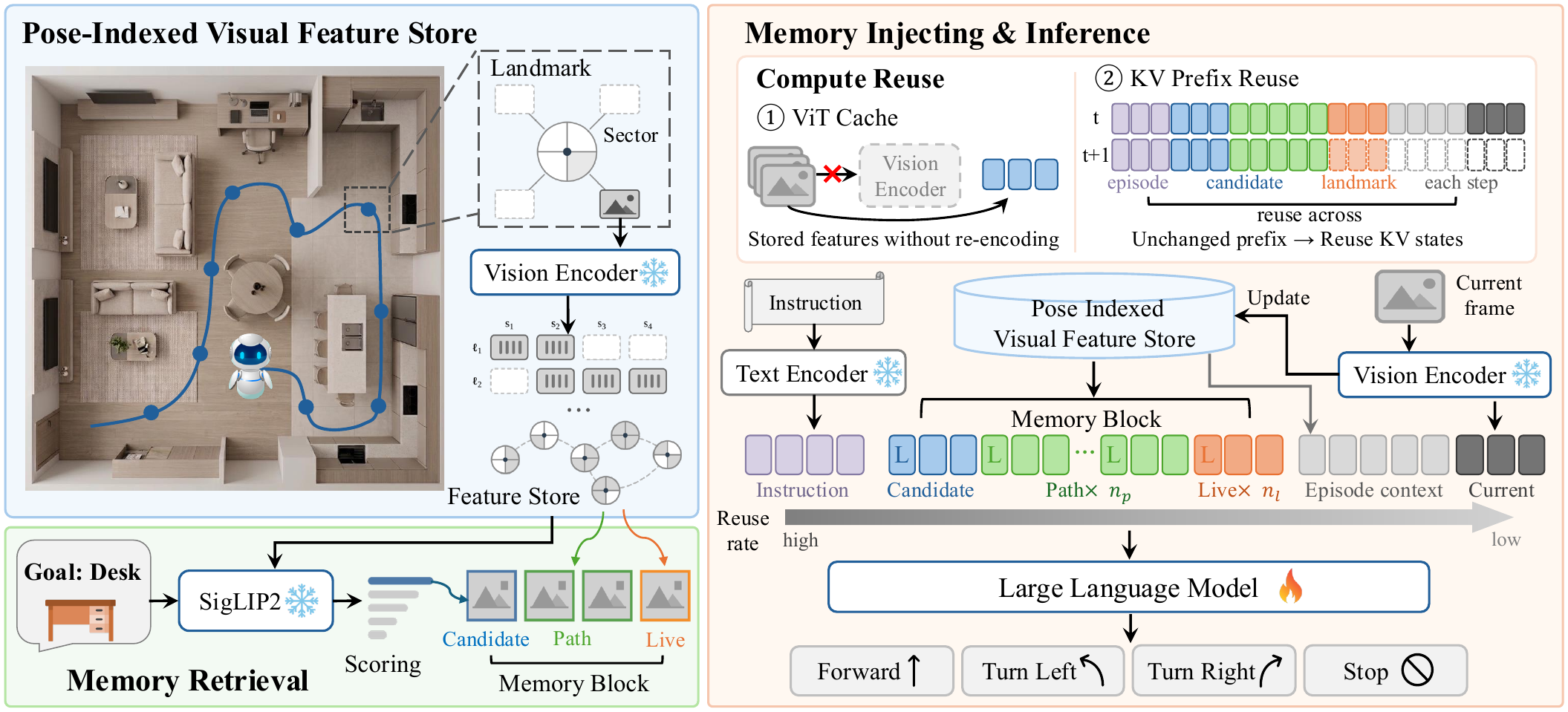}
  \caption{\textbf{Architecture of \sysname.} The agent's visual features are indexed by landmark and viewing direction into a persistent store (left). When a new instruction arrives, relevant frames are scored and assembled into a memory block of candidate, path, and live frames (bottom left). The memory block is prepended to the VLM's input, with a ViT cache that avoids re-encoding and tokens ordered by update frequency to maximize KV prefix reuse (right).}
  \vspace*{-0.2in}
  \label{fig:architecture}
\end{figure*}

\sysname maintains a pose-indexed store of visual features the vision encoder produces throughout the tour. The store persists across episode boundaries, making past observations available to subsequent object navigation episodes in the same scene. Fig.~\ref{fig:architecture} illustrates the overall design. As the agent navigates, \sysname indexes each encoded frame by the agent's position and viewing direction, retaining a compact set of representative observations per location (Sec.~\ref{subsec:store}). When a new object goal is issued, a scoring model ranks stored frames by relevance to the goal category and assembles a memory block that is prepended to the VLM's input (Sec.~\ref{subsec:selector}). By retaining the encoder's output rather than raw frames, \sysname avoids redundant visual encoding throughout the tour. The memory block is carefully arranged so that its prefix remains stable across consecutive steps, enabling KV cache reuse to reduce inference cost over long navigation horizons (Sec.~\ref{subsec:reuse}).

\subsection{Pose-Indexed Visual Feature Store}
\label{subsec:store}

As the agent navigates, it accumulates egocentric observations. To make these observations available to future object navigation episodes within the same tour, \sysname maintains a persistent memory store $\mathcal{S}$ that records the visual features the vision encoder has already computed, indexed by the pose at which each observation was taken. Concretely, for each frame $\mathbf{x}_t$ observed at pose $\mathbf{p}_t = (x_t, y_t, \theta_t)$, the store retains the visual feature $\mathbf{v}_t$ produced by the vision encoder together with the pose, as the pair $(\mathbf{v}_t, \mathbf{p}_t)$. Since the store holds the encoder's output rather than raw frames, a stored observation can later be supplied to the VLM directly without re-running the visual encoder.

\lead{Landmark-based indexing.} Naively retaining every encoded frame would cause the store to grow without bound. To keep it compact, \sysname organizes the store around spatial landmarks extracted from the agent's trajectory. As the agent moves, its path forms a walk graph, and a set of landmarks $\mathcal{L}$ is built incrementally from this graph. Each incoming frame is assigned to the nearest landmark $\ell \in \mathcal{L}$, and the viewing directions around each landmark are partitioned into $K$ angular sectors. Each sector retains a single representative frame, preferring the most recent observation and breaking ties by proximity to the sector center. The store thus keeps at most $K$ frames per landmark, ensuring that observations from the same position and similar viewing directions are consolidated, while observations from different directions are kept separately. The entire process is streaming: each frame is indexed in $O(1)$ time as it arrives, and the store persists across episode boundaries throughout the tour.

\subsection{Memory Retrieval and Injection}
\label{subsec:selector}

\lead{Candidate scoring.} At the start of each object navigation episode, \sysname scores every frame in the store that was recorded during all prior episodes against the current goal category using an image-text matching model~\citep{tschannen2025siglip2}, whose image embeddings are stored alongside the visual features in the store. The scores are reduced to one value per landmark by taking the maximum over all frames at that landmark. To balance relevance against reachability, the landmarks are then ranked by the ratio of normalized score to graph distance from the agent's current position:
\begin{equation}
  \ell^* = \arg\max_{\ell} \; \frac{\tilde{s}_\ell}{d_{\mathrm{graph}}(\mathbf{p}_{\mathrm{agent}},\, \mathbf{p}_\ell) + d_0},
  \label{eq:candidate-pick}
\end{equation}
where $\tilde{s}_\ell$ is the score of landmark $\ell$ clipped and rescaled to $[0, 1]$, $d_{\mathrm{graph}}$ is the shortest-path distance on the walk graph, and $d_0$ is a constant that prevents the ratio from diverging for nearby landmarks. The highest-scoring frame at $\ell^*$ is taken as the candidate frame. The candidate table is frozen for the entire episode. Landmarks whose sector the agent has already visited are masked out, so the agent does not pursue locations it has already inspected.

\lead{Slot assembly.} Once the candidate frame is determined, \sysname computes a shortest path on the walk graph from the agent's current landmark to the candidate's landmark. $n_p$ path frames are sampled at evenly spaced intervals along this route, each oriented in the direction of travel, previewing the route toward the candidate. $n_l$ live frames are selected at the next landmarks along the path, also facing the direction of travel, providing immediate guidance for the agent's next steps. The memory block thus contains up to $m = 1 + n_p + n_l$ frames.

\lead{Memory injection.} The selected memory frames are assembled into a compact block and prepended to the VLM's input, followed by the episode's visual stream compressed via online token merging~\citep{zhang2024uninavid}. Each memory frame contributes $n_v$ visual tokens, produced by spatially pooling the stored feature $\mathbf{v}_t$, plus one label token described below. This keeps the memory block and the episode context separate, so that the model retains its full view of the ongoing episode while gaining access to past observations. The memory block spans $m \cdot (n_v + 1)$ tokens in total.

\lead{Memory frame encoding.} Each memory frame carries a label token prepended to its visual tokens. The label token is a learned type embedding that identifies the frame's role (candidate, path, or live). To communicate the spatial relationship between memory frames and the current observation, we add a pose-aware bias directly to the attention logits. Encoding raw spatial coordinates as input tokens would be difficult for the LLM to interpret, and since the agent moves continuously, any coordinate-based representation would require recomputing the memory block and break the stable KV prefix that enables cache reuse. An attention-level bias avoids both issues: it depends only on the displacement between query and key poses and leaves cached key-value states untouched. The bias for attention head $h$ between a query token at pose $\mathbf{c}_q$ and a key token at pose $\mathbf{c}_k$ is
\begin{equation}
  b_h(\mathbf{c}_q, \mathbf{c}_k) = \rev{\frac{1}{2M}\sum_{j=1}^{M} g_h^{c(j)} \bigl[\cos(s_j \Delta c_j) + \sin(s_j \Delta c_j)\bigr], \qquad c(j)\in\{x,y,\theta\},}
  \label{eq:pose-bias}
\end{equation}
where $\Delta c_j$ is the relative displacement along the spatial axis assigned to frequency $j$, $s_j$ is its frequency scale, \rev{$g_h^{c}$ is a learnable gate of head $h$ for channel $c$ ($x$, $y$, or yaw), one set per layer,} and $M = 20$ is the total number of frequencies, each contributing both a cosine and a sine term. The cosine component encodes spatial proximity while the sine component \rev{resolves the sign of the displacement along each axis}. \rev{The bias is applied only between the current observation and the memory block, encoding where each stored frame lies relative to the agent's current pose. Attention among memory tokens carries no bias, leaving the memory prefix independent of the agent's position.} Translational displacements are projected into the agent's \rev{current} egocentric frame before encoding. Yaw frequencies are constrained to integers to ensure periodicity across the $\pm\pi$ boundary, while translational frequencies follow a geometric ladder from scene scale down to the store's spatial resolution. \rev{Each gate is initialized calibrated to the backbone's attention logit scale so that training begins close to the pretrained behavior, and training can then adjust how strongly each head uses it.} Together, the type embedding and spatial bias add only around 15K new parameters.

\lead{Memory block updates.} The candidate frame and path frames are selected when a new object goal is issued and remain in place during navigation. If the agent fails to get closer to the candidate for a sustained number of steps, the current candidate is retired and the next entry from the candidate table takes its place, with path frames recomputed from the agent's current position. The live frame updates more frequently, recomputed each time the agent crosses a landmark boundary to point to the next hop toward the current candidate. As a result, the memory block exhibits a layered stability: the candidate and path frames form a stable prefix that persists over long stretches of navigation, while only the trailing live frame adapts to the agent's local movement. This ordering is chosen to maximize the length of the reusable prefix, enabling the KV cache reuse mechanism (Sec.~\ref{subsec:reuse}). The complete per-step retrieval procedure is summarized in Sec.~\ref{appendix:algorithm}.

\subsection{ViT Cache and KV Prefix Reuse}
\label{subsec:reuse}

Equipping a navigation agent with memory typically increases inference cost, as additional observations lengthen the prompt and demand more computation at each step~\citep{yang2026efficientnav, wei2025streamvln}. \sysname offsets this cost through two reuse mechanisms.

\lead{Vision Transformer (ViT) cache.} When a stored frame is selected for the memory block, its visual feature $\mathbf{v}_t$ is read directly from the store and does not pass through the vision encoder again. Over the course of a tour, the store accumulates observations from an increasing number of locations, yet the encoding cost of each observation is paid only once, at the time it is first observed. The ViT cache thus decouples the cost of maintaining a large memory from the cost of using it.

\lead{KV prefix reuse.} At each navigation step, the VLM processes the full input during prefilling to populate its key-value (KV) cache before generating an action. As the memory block occupies the leading positions of the input, and the candidate and path frames within it remain unchanged as long as the current candidate persists, the KV states computed for this prefix can be carried across steps without recomputation. \rev{This holds at every layer: prefix tokens attend only to one another and receive no pose bias (Sec.~\ref{subsec:selector}), so their hidden states do not depend on the agent's current pose. The pose bias enters only the logits of the current observation's tokens, which are recomputed at every step.} Only the trailing live frame, which changes when the agent crosses a landmark boundary, and the subsequent episode context need to be processed anew. The prefilling cost is therefore reduced to the \rev{tokens after the stable prefix}.

Together, the ViT cache and KV prefix reuse allow \sysname to carry a persistent and growing memory throughout a tour while keeping inference cost comparable to a memoryless baseline. Both mechanisms draw on the same pose-indexed store, requiring no auxiliary data structures.

\section{Dataset and Training}
\label{sec:dataset}
\vspace*{-0.05in}

\lead{HM3D ObjectNav and OVON.} Standard object-goal navigation benchmarks such as HM3D ObjectNav~\citep{habitatchallenge2023} and HM3D-OVON~\citep{yokoyama2024ovon} evaluate each episode independently, resetting the agent between tasks. To create an iterative navigation setting, we organize episodes from the same scene into tours: within a tour, the agent navigates consecutive object goals without being reset, guided to each new starting position between episodes so that the full trajectory remains continuous. We refer to the resulting benchmarks as ObjectNav-Tour and OVON-Tour. For evaluation, ObjectNav-Tour covers 1,000 episodes and OVON-Tour covers 3,000 episodes per split, all across 36 HM3D v2~\citep{ramakrishnan2021hm3d} scenes. Each official evaluation episode appears exactly once across all tours, so results reported by methods that evaluate episodes independently remain directly comparable. For training, we apply the same construction to the training splits (145 scenes), producing 404,271 training frames. Further construction details are provided in Sec.~\ref{appendix:dataset}.

\lead{GOAT-Bench.} We also train and evaluate on GOAT-Bench~\citep{khanna2024goat}, a multi-goal navigation benchmark in which each episode consists of 5 to 10 consecutive sub-goals within the same scene. Unlike ObjectNav and OVON, GOAT episodes are already iterative by design, so no tour stitching is required. Goal modalities in GOAT are mixed. Following prior work~\citep{ren2025astranav}, we represent all goals as text strings. GOAT provides 360 evaluation episodes per evaluation split across 36 scenes. From its training split, we use 2,310 episodes totaling 295,501 frames.

\lead{Training objective.} At each training step, the model predicts an answer string containing a visibility tag followed by the next four navigation actions. The visibility tag describes the agent's proximity to the current goal using the same distance-to-viewpoint criterion as the evaluation metric, so that learning to predict visibility and learning when to stop are aligned. The training loss is standard next-token cross-entropy applied to the answer span with uniform weight across tokens. No auxiliary loss terms or prediction heads are introduced: the new supervision signal is packed into the same predicted string as the actions, adding zero hyperparameters and keeping the loss function identical between the memory-equipped and baseline models. Details are provided in Sec.~\ref{appendix:training}.

\lead{Training.} We train on a mixture of the ObjectNav-Tour, OVON-Tour, and GOAT-Bench training splits, totaling approximately 700K frames. Following~\citet{zhang2024uninavid}, the model uses EVA-CLIP~\citep{sun2023evaclip} as the vision encoder and Vicuna-7B~\citep{chiang2023vicuna} as the language backbone. The vision encoder is kept frozen throughout training. We add approximately 15K new parameters for the type embedding and spatial pose bias (Sec.~\ref{subsec:selector}) and fine-tune the full language model. Following the training strategy of visual instruction tuning~\citep{liu2023visual}, we optimize for a single epoch with a learning rate of $1 \times 10^{-5}$, cosine schedule, and an effective batch size of 128. Training takes approximately 200 GPU hours on NVIDIA RTX 6000 Ada GPUs.

\section{Experiments}
\label{sec:experiments}
\vspace*{-0.05in}

\subsection{Experimental Setup}
\label{subsec:setup}

\lead{Implementation details.} We set $K = 4$ angular sectors per landmark, matching the camera's horizontal field of view so that one frame approximately fills its sector. The memory block contains $n_p = 2$ path frames and $n_l = 1$ live frame, for a maximum of $m = 4$ memory frames. Each memory frame is represented by $n_v = 4$ visual tokens produced by coarse spatial pooling~\citep{li2024llamavid}, preserving the spatial structure of selectively retrieved frames. \rev{The spatial pose bias uses $M = 20$ frequencies, each with a cosine and a sine term, across three channels (4 for yaw, 8 each for $x$ and $y$, which share one ladder), with one learnable gate per channel on each attention head of every layer.} The candidate scoring applies a distance constant $d_0 = 64$\,m. The selection of all above parameters is detailed in Sec.~\ref{appendix:hyperparams}. We further deploy \sysname on a workstation with a single RTX 4090 GPU and on an NVIDIA Jetson Orin to measure inference latency in resource-constrained settings.

\lead{Benchmarks and metrics.} We evaluate on three benchmark families described in Sec.~\ref{sec:dataset}: ObjectNav-Tour, OVON-Tour, and GOAT-Bench. For ObjectNav-Tour and OVON-Tour, only the top rung of each tour is evaluated to avoid over-counting shallow episodes. The agent receives pose from the simulator at each step. We adopt the standard evaluation metrics~\citep{anderson2018evaluation} Success Rate (SR) and Success weighted by Path Length (SPL) to evaluate navigation accuracy. For system efficiency, we follow~\citet{yang2026efficientnav} to report (i) real-time latency (RtL): the average agent planning time in one navigation step, and (ii) end-to-end latency (E2EL): the average latency for the agent to complete one navigation task, including multiple navigation steps and moving time.

\subsection{Object-Goal Navigation Benchmarks}
\label{subsec:main-results}

\begin{table*}[t]
\centering
\caption{\textbf{SR and SPL comparison on ObjectNav-Tour and OVON-Tour.} ``Pano.''\ and ``Pose'' indicate whether panoramic images and pose are used as input. ``OD'' indicates on-device VLM inference rather than cloud-based planning. \textbf{Bold}: best; \underline{underline}: second best.}
\vspace*{-0.1in}
\label{tab:main-results}
\resizebox{0.95\textwidth}{!}{%
\begin{tabular}{@{}l|ccc|cc|cccccc@{}}
\toprule
                                   & \multicolumn{3}{c|}{\multirow{2}{*}{\textbf{Attributes}}}     & \multicolumn{2}{c|}{\multirow{2}{*}{\textbf{ObjectNav-Tour}}} & \multicolumn{6}{c}{\textbf{OVON-Tour}}                                                                          \\ \cmidrule(lr){7-12}
\textbf{Method}                    & \multicolumn{3}{c|}{}                                         & \multicolumn{2}{c|}{}                                         & \multicolumn{2}{c}{\textbf{Seen}} & \multicolumn{2}{c}{\textbf{Synonyms}} & \multicolumn{2}{c}{\textbf{Unseen}} \\ \cmidrule(lr){2-4}\cmidrule(lr){5-6}\cmidrule(lr){7-8}\cmidrule(lr){9-10}\cmidrule(lr){11-12}
                                   & Pano.     & Pose      & OD        & SR                 & \multicolumn{1}{c|}{SPL}                & SR              & SPL             & SR                & SPL               & SR               & SPL              \\ \midrule
\textit{Single-Episode Navigation} &           &           &           &                    & \multicolumn{1}{c|}{}                   &                 &                 &                   &                   &                  &                  \\
VLFM~\citep{yokoyama2024vlfm}       &           & \checkmark & \checkmark & 52.5               & \multicolumn{1}{c|}{30.4}               & 35.2            & 18.6            & 32.4              & 17.3              & 35.2             & 19.6             \\
CogNav~\citep{cao2025cognav}       &           & \checkmark &           & 72.5               & \multicolumn{1}{c|}{26.2}               & -               & -               & -                 & -                 & -                & -                \\
MTU3D~\citep{zhu2025mtu3d}         &           & \checkmark & \checkmark & -                  & \multicolumn{1}{c|}{-}                  & 55.0            & 23.6            & 45.0              & 14.7              & 40.8             & 12.1             \\
Uni-NaVid~\citep{zhang2024uninavid} &           &           & \checkmark & 73.7               & \multicolumn{1}{c|}{\textbf{37.1}}      & 41.3            & 21.1            & 43.9              & 21.8              & 39.5             & 19.8             \\
NavFoM~\citep{zhang2026navfom}      & \checkmark &           & \checkmark & -                  & \multicolumn{1}{c|}{-}                  & 40.1            & 27.1            & 45.4              & 32.6              & 45.2             & \underline{31.9} \\
ABot-N0~\citep{chu2026abot}        & \checkmark &           &           & -                  & \multicolumn{1}{c|}{-}                  & 55.3            & \underline{32.1}& 55.4              & \textbf{33.2}     & 54.0             & 30.5             \\
Qwen-RobotNav~\citep{zhang2026qwen} &           &           & \checkmark & \underline{75.6}   & \multicolumn{1}{c|}{30.6}               & 57.7            & 24.4            & \underline{60.1}  & 25.1              & 53.1             & 20.9             \\ \midrule
\textit{Iterative Navigation}      &           &           &           &                    & \multicolumn{1}{c|}{}                   &                 &                 &                   &                   &                  &                  \\
AstraNav-Memory~\citep{ren2025astranav}   & \checkmark &           & \checkmark & -                  & \multicolumn{1}{c|}{-}                  & \underline{62.1}& \textbf{34.2}   & 57.2              & \underline{33.0}  & \underline{55.5} & \textbf{32.5} \\
Uni-NaVid-Mem~\citep{zhang2024uninavid} &        &           & \checkmark & 65.5               & \multicolumn{1}{c|}{32.0}   & 37.1            & 18.6            & 39.5              & 17.7              & 36.9             & 16.8             \\
\midrule
\textbf{LociNav}                   &           & \checkmark & \checkmark & \textbf{78.5}      & \multicolumn{1}{c|}{\underline{36.3}}               & \textbf{65.5}   & \underline{32.1}& \textbf{62.4}     & 32.7              & \textbf{58.0}    & \underline{31.9}    \\ \bottomrule
\end{tabular}%
}
\end{table*}

\lead{ObjectNav-Tour and OVON-Tour.} As shown in Tab.~\ref{tab:main-results}, \sysname achieves the highest SR across all four evaluation splits. On ObjectNav-Tour, \sysname reaches 78.5 SR, surpassing Qwen-RobotNav~\citep{zhang2026qwen} (75.6) and Uni-NaVid~\citep{zhang2024uninavid} (73.7). On the three OVON-Tour splits, \sysname outperforms the iterative baseline AstraNav-Memory~\citep{ren2025astranav} by +3.4, +5.2, and +2.5 SR while operating with a single forward-facing camera rather than panoramic observations, which shows that goal-directed retrieval of stored visual observations effectively guides the agent toward goal objects. Uni-NaVid-Mem, a variant of Uni-NaVid~\citep{zhang2024uninavid} that retains its visual memory across episodes without resetting, degrades in both SR and SPL compared to the single-episode Uni-NaVid on all splits, as the extended history forces more aggressive token compression that dilutes the information density of past observations. \sysname achieves SPL close to ABot-N0~\citep{chu2026abot} and AstraNav-Memory but slightly lower on several splits. This is because their panoramic observations provide broader scene coverage for route planning, while \sysname tends to navigate toward stored locations along memorized paths to improve goal-finding rate but at the cost of longer paths.

\begin{table*}[t]
\centering
\caption{\textbf{SR and SPL comparison on GOAT-Bench~\citep{khanna2024goat}.} ``Pano.''\ and ``Pose'' indicate whether panoramic images and pose are used as input. ``OD'' indicates on-device VLM inference rather than cloud-based planning. \textbf{Bold}: best; \underline{underline}: second best.}
\vspace*{-0.1in}
\label{tab:goat-results}
\resizebox{0.9\textwidth}{!}{%
\begin{tabular}{@{}l|ccc|cccccc@{}}
\toprule
\multirow{2}{*}{\textbf{Method}} & \multicolumn{3}{c|}{\textbf{Attributes}}                                              & \multicolumn{2}{c}{\textbf{Seen}}           & \multicolumn{2}{c}{\textbf{Synonyms}}       & \multicolumn{2}{c}{\textbf{Unseen}}         \\ \cmidrule(l){2-10}
                                 & Pano.                & Pose                          & OD                             & SR                   & SPL                  & SR                   & SPL                  & SR                   & SPL                  \\ \midrule
Modular GOAT~\citep{chang2023goat}                     &                      & \checkmark                     & \checkmark                      & 26.3                 & 17.5                 & 33.8                 & 24.4                 & 24.9                 & 17.2                 \\
Modular CLIP on Wheels~\citep{chang2023goat}           &                      & \checkmark                     & \checkmark                      & 14.8                 & 8.7                  & 18.5                 & 11.5                 & 16.1                 & 10.4                 \\
SenseAct-NN Skill Chain~\citep{khanna2024goat}         &                      & \checkmark                     & \checkmark                      & 29.2                 & 12.8                 & 38.2                 & 15.2                 & 29.5                 & 11.3                 \\
SenseAct-NN Monolithic~\citep{khanna2024goat}          &                      & \checkmark                     & \checkmark                      & 16.8                 & 9.4                  & 18.5                 & 10.1                 & 12.3                 & 6.8                  \\
3DMem~\citep{yang20253dmem}      &                      & \checkmark                     &                                & -                    & -                    & -                    & -                    & 42.6                 & 22.8                 \\
EvoMemNav~\citep{ge2026evomemnav} &                      & \checkmark                     &                                & -                    & -                    & -                    & -                    & 59.6                 & 38.9                 \\
MTU3D~\citep{zhu2025mtu3d}       &                      & \checkmark                     & \checkmark                      & 52.2                 & 30.5                 & 48.4                 & 30.3                 & 47.2                 & 27.7                 \\
AstraNav-Memory~\citep{ren2025astranav}                & \checkmark            &                               & \checkmark                      & \underline{65.5}     & \textbf{49.0}        & \textbf{66.8}        & \textbf{54.7}        & \underline{62.7}     & \textbf{56.9}        \\ \midrule
\textbf{LociNav}                 &                      & \checkmark                     & \checkmark                      & \textbf{67.1}        & \underline{45.5}     & \underline{66.0}     & \underline{53.8}     & \textbf{64.6}        & \underline{51.1}     \\ \bottomrule
\end{tabular}%
}
\vspace*{-0.1in}
\end{table*}

\lead{GOAT-Bench.} As shown in Tab.~\ref{tab:goat-results}, \sysname outperforms AstraNav-Memory~\citep{ren2025astranav} by +1.6 and +1.9 SR on the Seen and Unseen splits but is slightly lower on Synonyms (66.0 vs.\ 66.8), while operating with a single forward-facing camera rather than panoramic observations. \sysname achieves higher SPL than all other baselines but lower than AstraNav-Memory, as panoramic observations provide broader scene coverage that benefits path efficiency. The gains of SR on GOAT-Bench are smaller than on ObjectNav-Tour and OVON-Tour, which is consistent with the shorter episode structure of GOAT-Bench: each episode contains 5 to 10 sub-goals (Tab.~\ref{tab:tour-stats}) compared to tours of up to 28 sub-goals, leaving fewer stored observations for retrieval.

\begin{figure*}[t]
  \begin{minipage}[t]{0.6\textwidth}
    \centering
    \includegraphics[width=\textwidth]{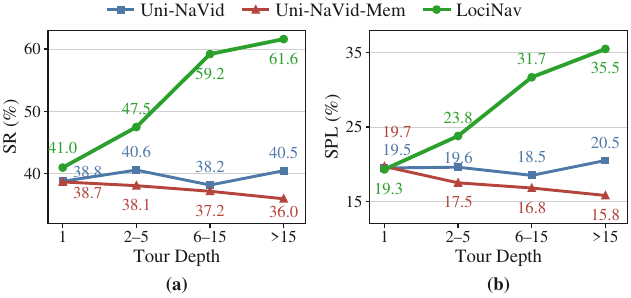}
    \vspace*{-0.2in}
    \captionof{figure}{SR and SPL comparison at different tour depth on OVON-Tour Unseen.}
    \label{fig:depth-curve}
  \end{minipage}%
  \hfill
  \begin{minipage}[t]{0.35\textwidth}
    \centering
    \includegraphics[width=\textwidth]{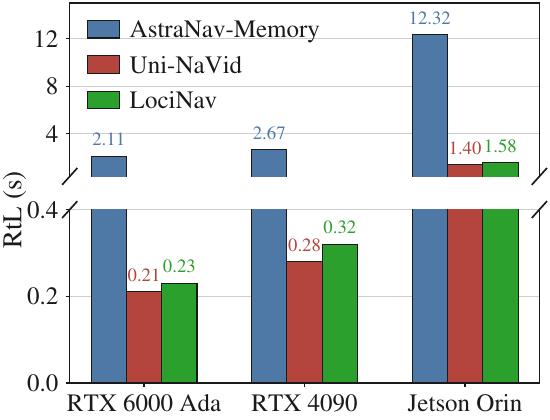}
    \vspace*{-0.2in}
    \captionof{figure}{Real-time latency (RtL) comparison across platforms.}
    \label{fig:latency-bar}
  \end{minipage}
\end{figure*}

\lead{Effect of tour depth.} Fig.~\ref{fig:depth-curve} compares SR and SPL at different tour depths on the OVON-Tour unseen split, where depth indicates the position of an episode within the tour. Uni-NaVid~\citep{zhang2024uninavid} processes each episode independently and maintains flat SR and SPL across all depths. Uni-NaVid-Mem, which carries observations across episodes, gradually degrades in both metrics, as the fixed context budget forces increasingly  token compression over the growing history. \sysname achieves SR rising from 41.0 to 61.6 across the tour, as the pose-indexed store accumulates observations that provide increasingly complete scene coverage, and goal-directed retrieval supplies better target memory. SPL follows a similar upward trend (19.3 to 35.5) but with a smaller gain, as memory-guided navigation directs the agent along stored paths toward recalled target locations rather than necessarily the shortest route. Complete results across all splits are shown in Sec.~\ref{appendix:depth-curve}.

\begin{figure*}[t]
  \centering
  \includegraphics[width=\textwidth]{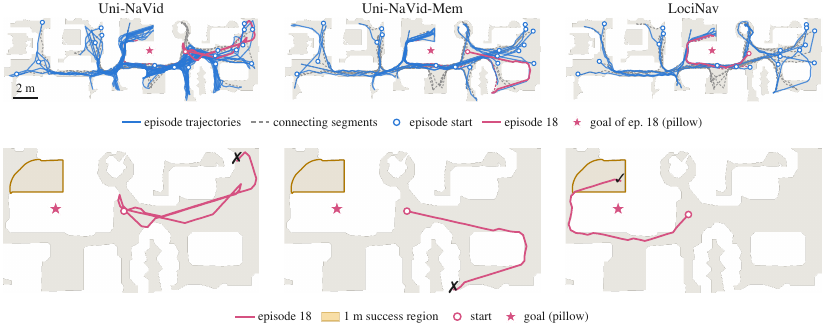}
  \caption{\rev{\textbf{Trajectory visualization on a 28-episode OVON-Tour.} Top: all episode trajectories of the tour for each method. Bottom: episode 18 (finding a pillow), with the 1\,m success region shown.}}
  \label{fig:vis-main}
\end{figure*}

\rev{\lead{Visualization of navigation trajectories.} Fig.~\ref{fig:vis-main} visualizes the trajectories of a 28-episode OVON-Tour. The top row shows all episode trajectories: \sysname covers noticeably less total distance than both baselines, indicating that it locates goal objects more efficiently by drawing on stored observations from prior episodes. The bottom row zooms into episode 18 (finding a pillow). Earlier episodes had traversed the area near the pillow, so \sysname retrieves the relevant observations and navigates directly to the target. Uni-NaVid, processing each episode independently, explores without direction and fails. Uni-NaVid-Mem carries memory across episodes but its compressed history cannot preserve the relevant observations, leading it away from the goal. Additional examples are provided in Sec.~\ref{appendix:visualization}.}

\subsection{Efficiency of \sysname}
\label{subsec:efficiency}

\begin{wraptable}{r}{0.6\textwidth}
\vspace{-13pt}
\centering
\caption{\textbf{RtL and E2EL comparison.} ``Mem'': persistent memory across episodes. ``OD'': on-device inference.}
\label{tab:latency-table}
\vspace{-6pt}
\resizebox{0.6\textwidth}{!}{%
\begin{tabular}{@{}l|cc|cc@{}}
\toprule
\textbf{Method} & Mem & OD & RtL (s) & E2EL (s) \\ \midrule
CogNav~\citep{cao2025cognav}          & \ding{55}    & \ding{55}    & 3.54     & 56.52     \\
Uni-NaVid~\citep{zhang2024uninavid}   & \ding{55}    & \ding{51}   & \textbf{0.21}    & 24.56     \\
Uni-NaVid-Mem~\citep{zhang2024uninavid} & \ding{51}   & \ding{51}   & \textbf{0.21}    & 28.90     \\
AstraNav-Memory~\citep{ren2025astranav} & \ding{51} & \ding{51}   & 2.11     & 118.47    \\ \midrule
\textbf{LociNav}                      & \ding{51}   & \ding{51}   & 0.24    & \textbf{17.03}     \\ \bottomrule
\end{tabular}%
}
\vspace{-10pt}
\end{wraptable}\textbf{Real-time and end-to-end latency comparison.} Tab.~\ref{tab:latency-table} compares the average RtL and E2EL on OVON-Tour unseen split with an RTX 6000 Ada GPU. CogNav~\citep{cao2025cognav} queries a cloud-based LLM for waypoint-level planning, which incurs the highest per-call latency (3.54 s) but requires fewer model calls than the other methods that plan continuous actions at every step. Uni-NaVid~\citep{zhang2024uninavid} and Uni-NaVid-Mem perform VLM inference with a fixed and compact token budget, achieving the lowest RtL (0.21 s) regardless of whether observations are carried across episodes. AstraNav-Memory~\citep{ren2025astranav} feeds up to 200 history frames into the VLM with vision encoding and compression at each step, which provides rich visual memory and achieves high SR and SPL (as shown in Tab.~\ref{tab:main-results}) but results in significantly higher RtL (2.11 s) and E2EL (118.47 s). \sysname also prepends a memory block to the VLM input but avoids redundant visual encoding through its ViT cache and arranges the memory tokens by update frequency so that the stable KV prefix can be reused across consecutive steps to reduce KV prefilling overhead. This yields an RtL of only 0.24 s, marginally above Uni-NaVid. Furthermore, \sysname achieves the lowest E2EL (17.03 s): compared to AstraNav-Memory, this stems from the per-step inference speedup ($9\times$ lower RtL), while compared to the memoryless Uni-NaVid, it results from fewer navigation steps.

\lead{Latency comparison on different platforms.} We deploy two on-device VLM baselines and \sysname on three platforms to evaluate per-step planning latency. As shown in Fig.~\ref{fig:latency-bar}, \sysname achieves RtL significantly lower than AstraNav-Memory~\citep{ren2025astranav} across all platforms ($9.2\times$ on RTX 6000 Ada, $8.3\times$ on RTX 4090, and $7.8\times$ on Jetson Orin), while maintaining only marginally higher latency than Uni-NaVid~\citep{zhang2024uninavid}, which operates with a compact token budget. \sysname thus attains navigation accuracy comparable to AstraNav-Memory at latency close to Uni-NaVid, as goal-directed memory retrieval efficiently supplies target-relevant observations without re-encoding a long visual history. On the RTX 6000 Ada and RTX 4090, \sysname achieves approximately 4 Hz and 3 Hz inference speed, and even on the resource-constrained Jetson Orin it sustains over 0.6 Hz.

\subsection{Ablation Study}
\label{subsec:ablation}

\begin{wraptable}{r}{0.3\textwidth}
\vspace{-14pt}
\centering
\caption{\textbf{Ablation study on the memory block structure.}}
\label{tab:memory-ablation}
\vspace{-6pt}
\resizebox{0.3\textwidth}{!}{%
\begin{tabular}{@{}ccc|cc@{}}
\toprule
Cand.  & Path   & Live   & SR   & SPL  \\ \midrule
\ding{55} & \ding{55} & \ding{55} & 41.2 & 22.0 \\
\ding{51} & \ding{55} & \ding{55} & 40.3 & 20.5 \\
\ding{51} & \ding{51} & \ding{55} & 45.4 & 24.7 \\
\ding{51} & \ding{55} & \ding{51} & 53.4 & 28.1 \\
\ding{51} & \ding{51} & \ding{51} & \textbf{61.6} & \textbf{31.6} \\ \bottomrule
\end{tabular}
}
\vspace{-10pt}
\end{wraptable}\textbf{Effectiveness of slots in the memory block.} Tab.~\ref{tab:memory-ablation} reports a cumulative ablation on the frame slots of the memory block, evaluated on a fixed OVON-Tour subset. Without memory, the fine-tuned model performs comparably to the Uni-NaVid baseline (Tab.~\ref{tab:main-results}). Supplying only the candidate frame slightly lowers both SR and SPL (40.3/20.5 vs.\ 41.2/22.0), as a single distant observation without spatial context does not help the model decide where to navigate. Adding path frames recovers and improves performance (45.4 SR) by previewing the route toward the candidate, while adding live frames yields a larger gain (53.4 SR) by providing immediate guidance around the agent's current position. The full memory block with all three slots achieves the best result (61.6 SR, 31.6 SPL), as it supplies both a complete route toward the recalled target and local directional cues. \rev{Sec.~\ref{appendix:budget-comparison} compares this structure with top-k retrieval at the same budget of four frames, confirming that the gain comes from route-guiding slots rather than from additional frames.}

\lead{Effectiveness of ViT cache and KV prefix reuse.} Tab.~\ref{tab:efficiency-ablation} ablates the two reuse mechanisms. Without either, the model re-encodes all memory frames and re-prefills the full input at every step, doubling latency over the non-memory backbone (0.41 vs.\ 0.21 s). Enabling the ViT cache eliminates redundant encoding of up to 4 frames per step, reducing RtL to 0.28 s. KV prefix reuse further avoids re-prefilling 
\begin{wraptable}{r}{0.5\textwidth}
\vspace{-2pt}
\centering
\caption{\textbf{Ablation study on the ViT and KV reuse modules.}}
\label{tab:efficiency-ablation}
\vspace{-6pt}
\resizebox{0.5\textwidth}{!}{%
\begin{tabular}{@{}cc|cccc@{}}
\toprule
ViT Cache & KV Reuse & \rev{SR} & \rev{SPL} & RtL (s) & E2EL (s) \\ \midrule
\ding{55}    & \ding{55}   & \rev{61.8} & \rev{31.5} & 0.41    & 29.64    \\
\ding{55}    & \ding{51}   & \rev{61.6} & \rev{31.5} & 0.36    & 26.85    \\
\ding{51}    & \ding{55}   & \rev{61.5} & \rev{31.6} & 0.28    & 22.12    \\
\ding{51}    & \ding{51}   & \rev{\textbf{61.6}} & \rev{\textbf{31.6}} & \textbf{0.25}    & \textbf{19.24}    \\ \midrule
\multicolumn{2}{c|}{non-memory baseline} & \rev{41.2} & \rev{22.0} & 0.21    & 25.23    \\ \bottomrule
\end{tabular}
}
\vspace{-10pt}
\end{wraptable}the stable memory block into the LLM's KV cache, bringing RtL down to 0.25 s. We detail the RtL breakdown in Sec~\ref{appendix:latency-breakdown}. \rev{All four configurations reach the same navigation performance (61.5--61.8 SR, 31.5--31.6 SPL), confirming that the reuse mechanisms do not affect navigation.} Together, the two mechanisms add only around 40 ms per step over the non-memory baseline, while the improved path efficiency (SPL) results in a lower overall task completion time (19.24 vs.\ 25.23 s).

\begin{wraptable}{r}{0.45\textwidth}
\vspace{-13pt}
\centering
\caption{\textbf{Comparison of different memory frame pose injection approaches.}}
\label{tab:pose-ablation}
\vspace{-6pt}
\resizebox{0.45\textwidth}{!}{%
\begin{tabular}{@{}l|ccc@{}}
\toprule
Method                         & SR   & SPL  & RtL (s) \\ \midrule
w/o pose injection              & 44.4 & 22.7 & 0.25    \\ \midrule
MLP embedding (world)          & 44.2 & 23.0 & 0.25    \\
MLP embedding (agent)          & 46.3 & 23.4 & 0.29    \\
RoPE                           & 52.8 & 25.9 & 0.28    \\
Additive attention bias (ours) & \textbf{61.6} & \textbf{31.6} & \textbf{0.25}    \\ \bottomrule
\end{tabular}
}
\vspace{-10pt}
\end{wraptable}\textbf{Comparison of frame pose injection approaches.} Tab.~\ref{tab:pose-ablation} compares different approaches for communicating memory frame poses to the model. Adding an MLP-based pose embedding to the label token yields SR close to the no-injection baseline in both world (44.2) and agent-relative (46.3) coordinates, indicating that the LLM struggles to interpret explicit spatial coordinates as input tokens. Overwriting the backbone's RoPE frequency pairs with spatial coordinates improves SR to 52.8 but repurposes model capacity originally devoted to sequential position encoding. Agent-relative representations and RoPE both encode coordinates that shift as the agent moves, requiring recomputation of the memory block and preventing KV prefix reuse. The additive attention bias avoids these issues: it operates on the displacement between query and key poses at the attention logit level, leaving cached key-value states untouched and enabling full prefix reuse. It achieves the highest SR (61.6) and SPL (31.6) at the lowest RtL (0.25 s).

\lead{Comparison of visual cache approaches.} We further compare caching raw images against caching ViT features at different spatial resolutions. Re-encoding raw images at each step incurs 0.85\,s RtL even after landmark-and-sector filtering, while caching the full ViT output ($n_v{=}64$) eliminates re-encoding and matches raw-image SR (65.0) at 0.70\,s but consumes 1.85\,GB per tour. Spatially pooling to $n_v{=}4$ reduces storage to 0.15\,GB and RtL to 0.25\,s at a modest SR trade-off (61.6), providing the best balance of accuracy, latency, and storage. Full results are provided in Sec.~\ref{appendix:cache-comparison}.

\section{Conclusion}
\label{sec:conclusion}
\vspace*{-0.1in}

We proposed \sysname, which equips VLM-based navigation agents with a pose-indexed store of computed visual features for iterative object-goal navigation. When a new goal is issued, \sysname scores stored observations by relevance to the goal category and assembles a compact memory block tailored to the target. The ViT cache and KV prefix reuse substantially reduce the cost of utilizing memory. Experiments on our self-constructed benchmarks demonstrate state-of-the-art navigation accuracy that improves with tour depth, at per-step latency comparable to the memoryless baseline.

\noindent\textbf{Limitations and Future Work.} Our evaluation is conducted in the Habitat simulator using image frames and poses provided by the simulator. While navigation platforms commonly provide continuous pose estimates through visual-inertial odometry or SLAM, real-world deployment introduces pose noise that may affect store indexing and retrieval quality. The design of \sysname is architecture-agnostic, though the quality of candidate scoring and visual understanding depends on the image-text matching model and the LLM backbone. We leave the extension to other VLMs and real-world deployment with robust pose estimation and onboard sensors in dynamic environments as future work.


\subsection*{AI use statement}
We used large language models for the following tasks. To implement code: model, training, and evaluation code written with LLM assistance was reviewed and tested by the authors, and the design of the method and of every experiment is our own. To draft and edit manuscript text from author-supplied results and arguments, with all content reviewed and revised by the authors. We did not use generative AI tools to design the method, to design experiments, or to interpret results.

\subsection*{Ethics statement}
This work uses the publicly released HM3D~\citep{ramakrishnan2021hm3d} and GOAT-Bench~\citep{khanna2024goat} datasets under their respective licenses and involves no experiments with human subjects. All experiments are conducted in the Habitat simulator~\citep{savva2019habitat} with no real-world data collection. As with other embodied navigation systems, the method could be applied to autonomous agents operating in real environments. Deployment in settings involving human occupants should follow appropriate privacy and safety guidelines.

\subsection*{Reproducibility statement}
We will release our code, trained model weights, and dataset construction scripts upon acceptance. Sec.~\ref{sec:method} describes the full system design, including the store organization, retrieval algorithm, and pose bias mechanism. Sec.~\ref{sec:dataset} details the dataset and training procedure, including the tour construction protocol, expert policy, and training objective. Sec.~\ref{subsec:setup} specifies the implementation details and evaluation metrics. Sec.~\ref{appendix:dataset} provides additional dataset construction details and evaluation statistics, Sec.~\ref{appendix:training} gives the full training hyperparameters, and Sec.~\ref{appendix:hyperparams} documents the design hyperparameter selection. Algorithm~\ref{alg:retrieval} in Sec.~\ref{appendix:algorithm} provides the complete per-step retrieval procedure.


\venuebibliography

\appendix


\section{Memory Retrieval Algorithm}
\label{appendix:algorithm}

Algorithm~\ref{alg:retrieval} describes the complete memory block assembly procedure that \sysname executes at each navigation step. If the store is empty (first episode of a tour), the memory block is omitted and the model receives only the episode context. Otherwise, the candidate table is built once at the start of each episode and remains frozen thereafter. The candidate and path frames persist until a stall is detected or the episode ends, while the live frame is recomputed whenever the agent crosses a landmark boundary. The resulting memory block is ordered so that the stable frames (candidate and path) occupy the prefix, maximizing KV cache reuse.

\begin{algorithm}[t]
\caption{Memory Block Assembly (per navigation step)}
\label{alg:retrieval}
\KwIn{Store $\mathcal{S}$, goal category $g$, walk graph $G$, agent landmark $\ell_{\mathrm{now}}$}
\KwOut{Memory block $\mathcal{B}$}
\If{$\mathcal{S}$ contains no prior-episode frames}{
  \Return{$\varnothing$} \tcp*{first episode}
}
\If{new episode}{
  Score all prior-episode frames in $\mathcal{S}$ against $g$\;
  Build candidate table ranked by $\tilde{s}_\ell / (d_{\mathrm{graph}} + d_0)$ \tcp*{Eq.~\ref{eq:candidate-pick}}
  Select first candidate $\ell^*$ from table\;
  Compute shortest path $P \leftarrow G.\mathrm{path}(\ell_{\mathrm{now}}, \ell^*)$\;
  Sample $n_p$ path frames along $P$\;
  Live frame $\leftarrow$ frame at next hop along $P$\;
}
\If{candidate $\ell^* = \varnothing$ \textbf{or} stall detected}{
  Select next unmasked candidate $\ell^*$ from table\;
  Recompute $P \leftarrow G.\mathrm{path}(\ell_{\mathrm{now}}, \ell^*)$\;
  Sample $n_p$ path frames along $P$\;
}
\If{agent crossed landmark boundary}{
  Live frame $\leftarrow$ frame at the next hop along $P$\;
}
$\mathcal{B} \leftarrow [\text{candidate},\; \text{path}_1, \ldots, \text{path}_{n_p},\; \text{live}_1, \ldots, \text{live}_{n_l}]$\;
Prepend label tokens; apply pose bias (current-observation queries $\to$ memory keys)\;
\Return{$\mathcal{B}$}
\end{algorithm}

\section{Dataset Construction Details}
\label{appendix:dataset}

\lead{Tour structure.} Tours are constructed by organizing episodes from the same scene into nested prefixes (rungs). A master tour of depth $D$ yields rungs at depths $k \in \{1, 2, 4, 8, 16, D\}$, where rung $k$ consists of the first $k$ episodes of the master. Evaluation runs only the top rung of each master tour to avoid over-counting episodes at shallow depths, where the memory store is least populated.

\lead{Connecting segments.} Between consecutive episodes of a tour, an oracle phase driven by the simulator's shortest-path follower~\citep{savva2019habitat} walks the agent to the next episode's starting position and turns to match its starting heading. The observations from these connecting legs are recorded in the persistent store but are excluded from training supervision.

\lead{Training corpus construction.} Training tours are constructed identically to evaluation tours, using the HM3D ObjectNav and OVON training splits (145 scenes). GOAT-Bench training episodes are used directly without stitching, as they are natively iterative. A three-state search expert generates training trajectories for all three sources (Sec.~\ref{sec:dataset}). Episodes in which the expert fails to reach the goal viewpoint are excluded before tour construction, removing 7.3\% of OVON episodes and 5.1\% of ObjectNav episodes. Tours are then built from the remaining successful episodes. The final training set contains 6,587 OVON, 2,845 ObjectNav, and 2,310 GOAT episodes, totaling 699,772 frames. Training samples are drawn at natural proportions (mixture weights equal to each venue's frame count).

\lead{Expert trajectories.} For all three sources, training trajectories are generated by a search expert that explores frontiers when no goal-relevant memory is available, follows stored observations when memory provides a candidate, and navigates directly to the goal when it becomes visible. Following MTU3D~\citep{zhu2025mtu3d}, navigation data is composed of four discrete actions: \texttt{MOVE\_FORWARD}, \texttt{TURN\_LEFT}, \texttt{TURN\_RIGHT}, and \texttt{STOP}. The resulting trajectories contain exploration, looking around, and recovery from incorrect candidates, capturing behaviors that a shortest-path oracle cannot exhibit.

\lead{Expert policy.} Training trajectories are generated by a three-state search expert rather than a shortest-path oracle. The expert operates in one of three states at each step:

\begin{itemize}[nosep,leftmargin=1em]
\item \textbf{Visible:} A goal instance is detected in the current view (in frustum, unoccluded, within range). The expert follows the shortest path to that instance's nearest viewpoint and stops.
\item \textbf{Memory:} The goal is not currently visible, but the memory store contains a candidate. The expert navigates to the candidate's landmark. If it arrives without seeing the goal, it looks around, retires the candidate, and tries the next one.
\item \textbf{Frontier:} No candidates remain. The expert walks to the nearest unexplored frontier, looks around, and repeats.
\end{itemize}

The simulator's shortest-path follower~\citep{savva2019habitat} executes each step, but the goal position is never taken from privileged information: it comes only from what is currently visible, what the store remembers, or the navmesh structure.

\lead{Evaluation statistics.} Table~\ref{tab:tour-stats} summarizes the benchmarks used for evaluation. ObjectNav-Tour and OVON-Tour are constructed from standard HM3D evaluation splits, with tours of depth up to 28 episodes. GOAT-Bench episodes are natively iterative, with 5 to 10 sub-goals per episode. All ObjectNav-Tour and OVON-Tour benchmarks share the same 36 HM3D v2 validation scenes, and each official episode appears exactly once.

\begin{table}[h]
\centering
\caption{Evaluation benchmark statistics.}
\label{tab:tour-stats}
\resizebox{0.75\textwidth}{!}{%
\begin{tabular}{@{}lcccc@{}}
\toprule
\textbf{Benchmark} & \textbf{Tours} & \textbf{Episodes} & \textbf{Scenes} & \textbf{Depth} \\
\midrule
ObjectNav-Tour val & 36 & 1,000 & 36 & 1--28 sub-goals \\
OVON-Tour val\_seen & 122 & 3,000 & 36 & 1--28 sub-goals \\
OVON-Tour val\_seen\_syn. & 124 & 3,000 & 36 & 1--28 sub-goals \\
OVON-Tour val\_unseen & 125 & 3,000 & 36 & 1--28 sub-goals \\
\midrule
GOAT-Bench val\_seen & 360 & --- & 36 & 5--10 sub-goals \\
GOAT-Bench val\_seen\_syn. & 340 & --- & 34 & 5--10 sub-goals \\
GOAT-Bench val\_unseen & 360 & --- & 36 & 5--10 sub-goals \\
\bottomrule
\end{tabular}%
}
\end{table}

\section{Training Details}
\label{appendix:training}

\lead{Visibility tag (\texttt{see}).} The \texttt{see} tag is a four-way label assigned to each training frame based on the agent's distance to the nearest viewpoint of the current goal category, using the same \texttt{distance\_to\_goal} criterion as the evaluation metric:

\begin{itemize}[nosep,leftmargin=1em]
\item \texttt{here}: the goal is visible in the current view and the geodesic distance to its nearest viewpoint is $\leq 1.0$\,m.
\item \texttt{near}: the goal is visible and the distance is between 1.0\,m and 3.0\,m.
\item \texttt{far}: the goal is visible but the distance exceeds 3.0\,m.
\item \texttt{no}: the goal is not visible in the current view (regardless of distance).
\end{itemize}

By aligning the \texttt{see} labels with the evaluation criterion, learning to predict \texttt{here} is equivalent to learning when the agent has reached the goal.

\lead{Training hyperparameters.} The vision encoder (EVA-CLIP~\citep{sun2023evaclip}) is frozen throughout training, while the full Vicuna-7B~\citep{chiang2023vicuna} language model is fine-tuned. Approximately 15K new parameters are added for the type embedding (12,288) and attention gates (1,024 for each channel). We train for a single epoch on approximately 700K frames (ObjectNav + OVON + GOAT), mixed at natural frame-count proportions. The learning rate is $1 \times 10^{-5}$ with a cosine schedule and 3\% warmup, weight decay is 0, the effective batch size is 128, and the maximum sequence length is 2048 tokens. We use FSDP full sharding because ZeRO-2 exceeds GPU memory at all tested micro-batch sizes. The frozen vision encoder's forward pass is chunked along the frame axis (chunk size 128) to limit peak memory, verified to produce bit-identical outputs to the unchunked version. Training takes approximately 200 GPU hours on 4 NVIDIA RTX 6000 Ada GPUs (48\,GB each).

\section{Design Hyperparameters}
\label{appendix:hyperparams}

\lead{Landmark and sector parameters.} Landmarks are instantiated online as the agent moves: each incoming frame is assigned to the nearest existing landmark within a horizontal distance of $D = 1.0$\,m and a vertical distance of $1.0$\,m. If no landmark qualifies, a new one is created at the frame's position. Landmark centers are fixed once created. Each landmark partitions viewing directions into $K = 4$ angular sectors, and each sector retains a single representative frame, preferring the most recent observation and breaking ties by proximity to the sector center.

\begin{figure}[h]
  \centering
  \includegraphics[width=0.4\textwidth]{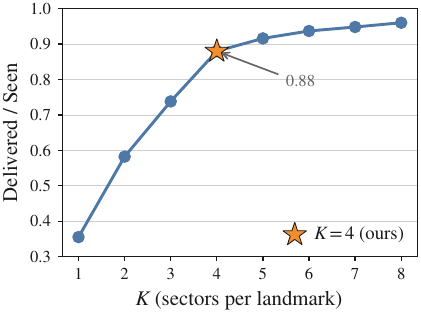}
  \caption{\textbf{Panoramic coverage retained by $K$ stored frames per landmark.} The marginal gain drops sharply at $K = 4$, which matches the camera's 79-degree horizontal field of view.}
  \label{fig:k-ablation}
\end{figure}

\lead{Sectors per landmark ($K$).} We measure the fraction of the panoramic coverage retained by $K$ stored frames per landmark across 1,000 evaluation episodes (2,372 landmarks). As shown in Fig.~\ref{fig:k-ablation}, the marginal gain drops sharply at $K = 4$: from $K = 3$ to $K = 4$ the gain is $+14.2$ percentage points, while from $K = 4$ to $K = 5$ it falls to $+3.6$ pp. This knee coincides with a geometric explanation: $K = 4$ yields 90-degree sectors, which nearly match the camera's horizontal field of view (79 degrees), so one frame approximately fills its sector.

\begin{figure}[h]
  \centering
  \begin{minipage}[t]{0.48\textwidth}
    \centering
    \includegraphics[width=\textwidth]{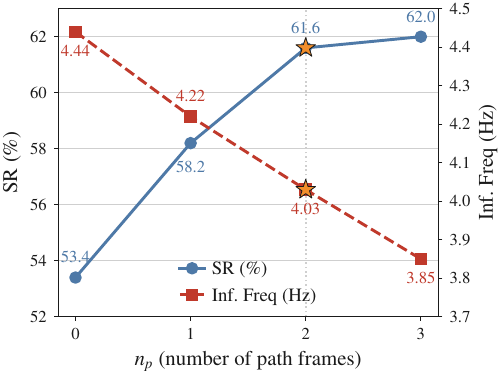}
  \end{minipage}%
  \hfill
  \begin{minipage}[t]{0.48\textwidth}
    \centering
    \includegraphics[width=\textwidth]{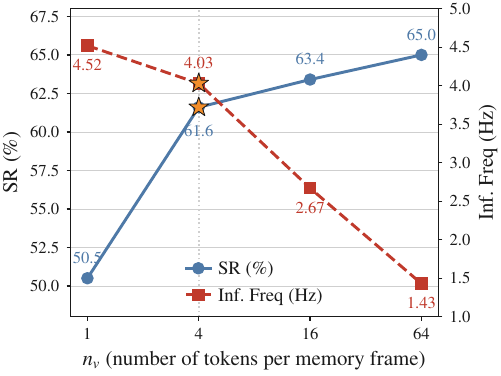}
  \end{minipage}
  \caption{\textbf{Accuracy-efficiency trade-off for (a) the number of path frames $n_p$ and (b) the number of visual tokens per memory frame $n_v$.} Stars mark the chosen operating points ($n_p = 2$, $n_v = 4$).}
  \label{fig:np-nv-ablation}
\end{figure}

\lead{Path frames ($n_p$) and memory frame tokens ($n_v$).} Fig.~\ref{fig:np-nv-ablation} sweeps $n_p$ (the number of path frames) and $n_v$ (the number of visual tokens per memory frame), plotting SR against inference frequency to visualize the accuracy-efficiency trade-off. Increasing $n_p$ from 0 to 2 yields a large SR gain (+8.2) with only a modest frequency drop (4.44 to 4.03\,Hz), while the gain from 2 to 3 is marginal (+0.4). We therefore set $n_p = 2$. For $n_v$, a single token ($n_v = 1$) loses too much spatial detail (50.5 SR), while $n_v = 16$ and 64 improve SR by only 1.8 and 3.4 over $n_v = 4$ but reduce frequency to 2.67 and 1.43\,Hz. We choose $n_v = 4$, which retains the $2 \times 2$ spatial structure of the pooled feature while keeping inference above 4\,Hz.

\lead{Spatial pose bias.} The pose bias (Eq.~\ref{eq:pose-bias}) uses \rev{$M = 20$ frequencies, each with a cosine and a sine term, distributed across three spatial channels}. \rev{The displacement between the agent's current pose $(x_t, y_t, \theta_t)$ and a memory frame's stored pose $(x_k, y_k, \theta_k)$ is projected into the agent's egocentric frame: $(\Delta x, \Delta y) = R(\theta_t)^{\top}(x_k - x_t,\; y_k - y_t)$, $\Delta\theta = \theta_k - \theta_t$, where $R(\theta)$ is the 2-D rotation by $\theta$.} The yaw channel uses 4 frequencies constrained to integers $s \in \{1, 2, 3, 4\}$, which ensures that the bias is exactly periodic across the $\pm\pi$ boundary. The resolution is set by the store's angular sector width (90 degrees at $K = 4$). The horizontal $x$ and $y$ channels each use 8 frequencies arranged in a geometric ladder from $\pi / S_{\max}$ to $\pi / r$, where $S_{\max}$ is the maximum scene diameter and $r$ is the store's spatial cell radius, covering spatial relationships from room scale down to the landmark resolution. \rev{Each attention head in each layer receives three scalar gates, one per channel ($x$, $y$, and yaw), all initialized at $g_{\mathrm{init}} \approx 1.0 \times \sigma_{\mathrm{logit}}$}, where $\sigma_{\mathrm{logit}}$ is the measured standard deviation of the backbone's attention logits. This places the initial bias magnitude at a level that is perceptible but not dominant, allowing training to amplify or suppress spatial awareness per head.

\lead{Distance constant ($d_0$).} The candidate scoring formula (Eq.~\ref{eq:candidate-pick}) divides the normalized score by $d_{\mathrm{graph}} + d_0$. With $d_0 = 64$\,m and a median graph distance of approximately 13\,m in our training scenes, the denominator varies by at most $1.6\times$ across candidates, producing a mild bias toward nearby candidates without collapsing into a nearest-first rule. This value was selected to balance relevance against reachability based on a grid search over $d_0 \in \{0.25, 1, 4, 16, 64, \infty\}$.

\lead{Evaluation metrics.} Success Rate (SR) is the fraction of episodes in which the agent calls \texttt{STOP} within 1.0\,m geodesic distance of the nearest goal viewpoint. Success weighted by Path Length (SPL)~\citep{anderson2018evaluation} additionally penalizes inefficient paths: $\mathrm{SPL} = \frac{1}{N} \sum_{i=1}^{N} S_i \frac{L_i^*}{\max(L_i, L_i^*)}$, where $S_i \in \{0, 1\}$ is the success indicator, $L_i^*$ is the shortest-path length, and $L_i$ is the agent's actual path length.

\section{Additional Evaluation Results}
\label{appendix:additional-eval}

\subsection{Performance across Tour Depths}
\label{appendix:depth-curve}

\begin{figure*}[t]
  \centering
  \includegraphics[width=0.8\textwidth]{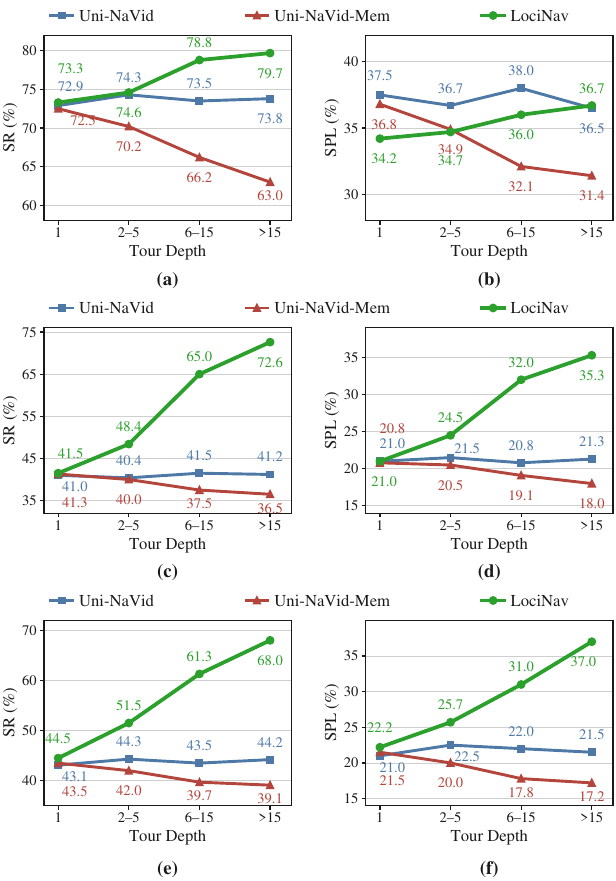}
  \caption{\textbf{SR and SPL comparison at different tour depths on ObjectNav-Tour (a, b), OVON-Tour Seen (c, d), and OVON-Tour Synonyms (e, f).}}
  \label{fig:appendix-depth-curve}
  \vspace*{-0.1in}
\end{figure*}

Fig.~\ref{fig:appendix-depth-curve} extends the tour-depth analysis of Sec.~\ref{subsec:main-results} to the remaining three evaluation splits. The trends are consistent with the OVON-Tour Unseen results in Fig.~\ref{fig:depth-curve}. On both OVON-Tour Seen and Synonyms, \sysname shows a steep SR increase with tour depth (41.5 to 72.6 and 44.5 to 68.0), while Uni-NaVid~\citep{zhang2024uninavid} remains flat and Uni-NaVid-Mem gradually degrades. SPL follows the same pattern, rising from around 21 to above 35 for \sysname while declining for Uni-NaVid-Mem. On ObjectNav-Tour, where the closed category set makes goals easier to locate, all three methods start from a higher baseline (SR above 72). \sysname still improves with depth (73.3 to 79.7), though the margin is smaller than on OVON-Tour, consistent with the reduced difficulty. Uni-NaVid-Mem degrades more steeply on ObjectNav-Tour (72.5 to 63.0) than on the OVON splits, suggesting that the token compression bottleneck is more harmful when the baseline performance is high and small accuracy losses are more visible.

\subsection{Ablation Study on Inference Latency Breakdown}
\label{appendix:latency-breakdown}

\begin{table}[t]
\centering
\caption{\textbf{Inference latency breakdown by component.}}
\label{tab:ablation-breakdown}
\vspace*{-0.1in}
\resizebox{0.85\textwidth}{!}{%
\begin{tabular}{@{}cc|ccc|c@{}}
\toprule
ViT Cache & KV Reuse & ViT Encoding (ms) & KV Prefilling (ms) & Decoding (ms) & Total (ms) \\ \midrule
\ding{55}    & \ding{55}   & 148               & 149                & 110           & 407        \\
\ding{55}    & \ding{51}   & 145               & 102                & 109           & 356        \\
\ding{51}    & \ding{55}   & \textbf{42}                & 134                & \textbf{108}           & 284        \\
\ding{51}    & \ding{51}   & \textbf{42}                & \textbf{97}                 & 109           & \textbf{248}        \\ \bottomrule
\end{tabular}%
}
\vspace*{-0.2in}
\end{table}

Tab.~\ref{tab:ablation-breakdown} breaks down the per-step inference latency of Tab.~\ref{tab:efficiency-ablation} into three phases: ViT encoding, KV prefilling, and decoding. Without either reuse mechanism, ViT encoding and KV prefilling each take roughly 150\,ms, dominating the total latency. The ViT cache eliminates redundant visual encoding of memory frames, reducing ViT encoding from 148 to 42\,ms. KV prefix reuse avoids re-prefilling the stable memory tokens, cutting KV prefilling from 134 to 97\,ms (with ViT cache enabled). Decoding time remains approximately constant (${\sim}$109\,ms) across all configurations, confirming that the reuse mechanisms affect only the input processing phases without impacting action generation.

\subsection{\rev{Additional Memory Retrieval Approaches}}
\label{appendix:budget-comparison}

\rev{Tab.~\ref{tab:budget-comparison} compares \sysname's candidate/path/live structure with goal-relevant top-k retrieval at the same budget of four frames (20 tokens), trained and evaluated on the OVON-Tour ablation subset.}

\begin{table}[h]
\centering
\caption{\rev{\textbf{Comparison with top-k retrieval at the same budget.}}}
\label{tab:budget-comparison}
\resizebox{0.6\textwidth}{!}{%
\begin{tabular}{@{}l|cccc@{}}
\toprule
Memory block & Frames & Tokens & SR & SPL \\ \midrule
No memory & 0 & 0 & 41.2 & 22.0 \\
Top-1 candidate & 1 & 5 & 40.3 & 20.5 \\
Candidate + live & 2 & 10 & 53.4 & 28.1 \\
Top-4 candidates & 4 & 20 & 31.5 & 21.1 \\
Top-3 candidates + live & 4 & 20 & 46.6 & 24.8 \\
\sysname (cand.\ + 2 path + live) & 4 & 20 & \textbf{61.6} & \textbf{31.6} \\ \bottomrule
\end{tabular}%
}
\end{table}

\rev{At the same budget, additional target views compete for the current decision without showing how to reach any of them: top-4 candidates fall below no memory (31.5 vs.\ 41.2), and even with the live frame, two extra candidates lower SR from 53.4 to 46.6. Spending the same two frames on path previews raises SR to 61.6, confirming that the gain comes from organizing memory as route guidance rather than from supplying more historical observations.}

\subsection{Visual Cache Approaches}
\label{appendix:cache-comparison}

\begin{table}[h]
\centering
\caption{\textbf{Comparison of different visual cache approaches.}}
\label{tab:ablation-cache}
\resizebox{0.65\textwidth}{!}{%
\begin{tabular}{@{}l|ccc@{}}
\toprule
Type                               & Storage (GB) & SR   & RtL (s) \\ \midrule
Raw image (all)                    & 3.25         & 63.7 & 1.47    \\
Raw image (landmarked \& sectored) & \textbf{0.13}         & \textbf{65.0} & 0.85    \\
ViT Cache (full, $n_v{=}64$)      & 1.85         & \textbf{65.0} & 0.70    \\
ViT Cache ($n_v{=}16$)            & 0.47         & 63.4 & 0.37    \\
ViT Cache ($n_v{=}4$)             & 0.15         & 61.6 & \textbf{0.25}    \\ \bottomrule
\end{tabular}%
}
\end{table}

Tab.~\ref{tab:ablation-cache} compares different approaches for caching visual observations across the tour. Storing raw images for all observed frames consumes 3.25\,GB per tour and requires re-encoding at each step, resulting in high RtL (1.47\,s). Applying the landmark-and-sector organization to raw images reduces storage to 0.13\,GB and RtL to 0.85\,s by limiting the number of retained frames, while achieving the highest SR (65.0). Caching the full ViT features ($n_v{=}64$) matches this SR at 0.70\,s RtL but requires 1.85\,GB, as the feature tensors are larger than compressed images. Spatially pooling the cached features to $n_v{=}16$ and $n_v{=}4$ tokens progressively reduces both storage and latency, with $n_v{=}4$ reaching 0.15\,GB and 0.25\,s RtL at a modest SR trade-off (61.6). \sysname uses this configuration, as it provides the best balance of storage, latency, and accuracy.

\subsection{\rev{Prefix Reuse Equivalence}}
\label{appendix:reuse-equivalence}

\rev{Tab.~\ref{tab:reuse-equivalence} compares prefix reuse with full recomputation on identical inputs across approximately 12.5k steps of the OVON-Tour ablation subset. Steps are grouped by the net heading change since the prefix was cached. The differences are at bf16 rounding level and do not grow with heading change, confirming that the cached prefix does not depend on the agent's pose (Sec.~\ref{subsec:reuse}).}

\begin{table}[h]
\centering
\caption{\rev{\textbf{Prefix reuse vs.\ full recomputation on identical inputs.}}}
\label{tab:reuse-equivalence}
\resizebox{0.75\textwidth}{!}{%
\begin{tabular}{@{}c|cccc@{}}
\toprule
Heading change & Share of steps & Max $\Delta$logit & Mean KL & Identical outputs \\ \midrule
$0^{\circ}$ & 8\% & 0.12 & 2.1e-6 & 99.0\% \\
$(0^{\circ}, 90^{\circ}]$ & 51\% & 0.14 & 1.8e-6 & 99.2\% \\
$(90^{\circ}, 180^{\circ}]$ & 41\% & 0.11 & 2.2e-6 & 99.3\% \\
All & 100\% & 0.14 & 2.0e-6 & 99.2\% \\ \bottomrule
\end{tabular}%
}
\end{table}

\subsection{\rev{Robustness to Pose Noise}}
\label{appendix:pose-noise}

\rev{Tab.~\ref{tab:pose-noise} evaluates \sysname under pose perturbations applied at test time without retraining on the OVON-Tour ablation subset. Every pose \sysname uses (store indexing, walk graph, candidate distances, pose bias, and stall detection) receives the perturbed pose. Bounded noise adds independent zero-mean Gaussian noise at every step, while cumulative drift integrates noisy odometry over the tour without correction.}

\begin{table}[h]
\centering
\caption{\rev{\textbf{Robustness to pose noise at test time.}}}
\label{tab:pose-noise}
\resizebox{0.5\textwidth}{!}{%
\begin{tabular}{@{}l|cc@{}}
\toprule
Pose noise & SR & SPL \\ \midrule
Ground truth & 61.6 & 31.6 \\
Bounded $\sigma$ = 0.1 m, 2$^{\circ}$ & 61.4 & 31.4 \\
Bounded $\sigma$ = 0.25 m, 5$^{\circ}$ & 61.0 & 31.2 \\
Bounded $\sigma$ = 0.5 m, 10$^{\circ}$ & 60.2 & 30.5 \\
Cumulative drift (mean 2.5 m, 7.5$^{\circ}$) & 53.5 & 27.8 \\
Non-memory baseline & 41.2 & 22.0 \\ \bottomrule
\end{tabular}%
}
\end{table}

\rev{With bounded noise up to 0.5\,m and 10$^{\circ}$, SR stays within 1.4 points of the noise-free result: landmarks (1\,m spacing) and sectors (90$^{\circ}$) absorb small errors, and the path and live frames guide the policy visually. Uncorrected drift lowers SR to 53.5, still 12.3 points above the non-memory baseline.}

\subsection{\rev{Additional Visualization Results}}
\label{appendix:visualization}

\begin{figure*}[t]
  \centering
  \includegraphics[width=\textwidth]{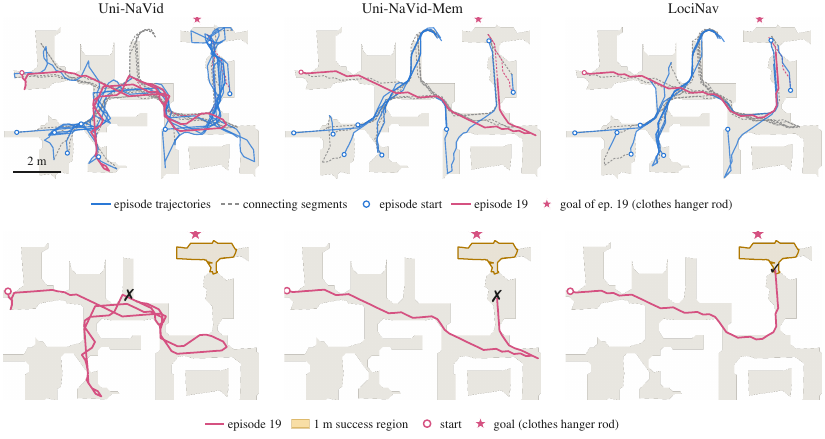}
  \vspace{0.1in}
  \includegraphics[width=\textwidth]{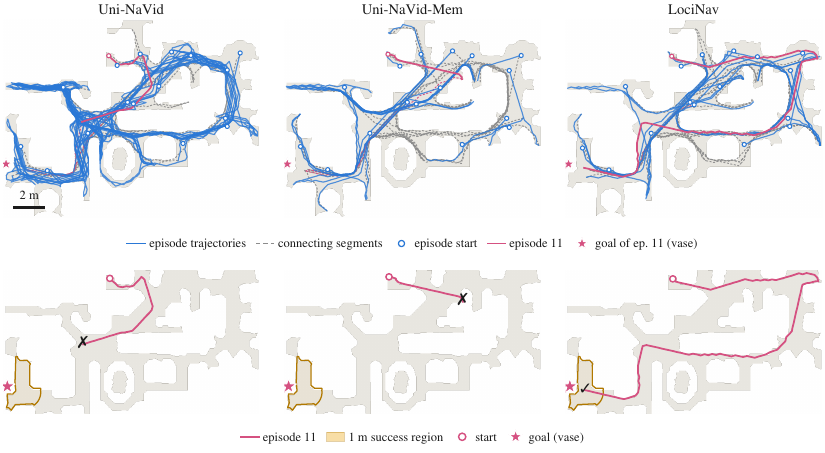}
  \caption{\rev{\textbf{Additional trajectory visualizations.} Top: a tour where episode 19 searches for a clothes hanger rod. Bottom: a tour where episode 11 searches for a vase. In each pair, the first row shows all episode trajectories and the second row zooms into the highlighted episode.}}
  \label{fig:vis-appendix}
\end{figure*}

\rev{Fig.~\ref{fig:vis-appendix} shows two additional examples. In the first tour (episode 19, clothes hanger rod), Uni-NaVid explores extensively without finding the target, and Uni-NaVid-Mem navigates toward the wrong area despite carrying history. \sysname retrieves observations from a prior episode that passed near the closet area and navigates directly to the goal. In the second tour (episode 11, vase), both baselines fail: Uni-NaVid stops prematurely in the wrong room, and Uni-NaVid-Mem heads in the opposite direction. \sysname follows the stored route toward the area where the vase was previously observed and succeeds. Across all three examples, \sysname's tour-level trajectories are noticeably shorter, reflecting its ability to reuse prior exploration rather than searching from scratch.}


\venuebackmatter

\end{document}